\documentclass[conference]{IEEEtran}
\IEEEoverridecommandlockouts

\usepackage{cite}
\usepackage{amsmath,amssymb}
\usepackage{bm}
\usepackage{graphicx}
\usepackage{xcolor}
\usepackage{colortbl}
\usepackage{multirow}
\usepackage{hyperref}
\usepackage{eso-pic}
\AddToShipoutPictureBG*{\AtPageLowerLeft{\raisebox{0.42in}{\makebox[\paperwidth]{\parbox{\textwidth}{\centering\fontsize{7}{8}\selectfont \copyright~2027 IEEE. Personal use of this material is permitted. Permission from IEEE must be obtained for all other uses, in any current or future media, including reprinting/republishing this material for advertising or promotional purposes, creating new collective works, for resale or redistribution to servers or lists, or reuse of any copyrighted component of this work in other works.}}}}}
\begin{document}

\title{Semantic Representations Across\\Imagery Conditions in EEG Decoding

\thanks{This work was partly supported by the Institute of Information \& Communications Technology Planning \& Evaluation (IITP) grant funded by the Korea government (MSIT) (No. RS-2019-II190079, Artificial Intelligence Graduate School Program (Korea University)) and the National Research Foundation of Korea (NRF) grant funded by the Korea government (MSIT) (No. RS-2026-25608054, Development of Agentic Brain-To-Speech Technology Based on a Neural Foundation Model).}
}

\author{\IEEEauthorblockN{Eunyeong Ko}
\IEEEauthorblockA{\textit{Dept. of Artificial Intelligence} \\
\textit{Korea University}\\
Seoul, Republic of Korea \\
eunyeong\_ko@korea.ac.kr}
\and
\IEEEauthorblockN{Ha-Na Jo}
\IEEEauthorblockA{\textit{Dept. of Artificial Intelligence} \\
\textit{Korea University}\\
Seoul, Republic of Korea \\
hn\_jo@korea.ac.kr}
\and
\IEEEauthorblockN{Jung-Sun Lee}
\IEEEauthorblockA{\textit{Dept. of Artificial Intelligence} \\
\textit{Korea University}\\
Seoul, Republic of Korea \\
jungsun\_lee@korea.ac.kr}
}
\maketitle

\begin{abstract}
Semantic decoding from electroencephalogram often assumes a fixed internal expression for each target, although the same communicative intent arises under different imagery conditions. We propose a multi-imagery paradigm in which identical semantic targets are expressed through word, sentence, and visual imagery alongside a rest state in 20 healthy participants. Signal analysis shows spectral and spatial variability specific to each participant and a weak positive correspondence of semantic target contrasts across imagery conditions. The imagery condition explains more signal variance than the semantic target. We further propose a decoder that combines fixed filter banks with a dual dilated block and evaluate cross-imagery decoding, in which the test imagery condition is unseen during training. After Holm correction, the proposed decoder exceeds chance level in all six directed imagery pairs, and seven baseline architectures also exceed chance level in most directions. Cross-imagery accuracy remains below the accuracy within the same imagery condition, which indicates partial transfer. In multi-imagery decoding, which pools all imagery conditions, the proposed decoder achieves the highest accuracy among the compared models. These findings suggest that decodable information partly carries over to imagery conditions unseen during training.
\end{abstract}

\begin{IEEEkeywords}
brain-computer interface, electroencephalogram, representation learning, imagined speech, semantic decoding
\end{IEEEkeywords}

\section{INTRODUCTION}
Decoding semantic content from electroencephalogram (EEG) is a promising route toward brain-computer interfaces (BCIs) for communication. Imagined speech decoding pursues this goal without overt speech or movement, although reported accuracies remain modest~\cite{intro, lee2021decoding, jeong2022competition}. Implanted cortical recordings achieve higher performance for attempted speech~\cite{moses2021neuroprosthesis}. Noninvasive studies also probe whether neural signals carry linguistic content and meaning~\cite{lee2023voicereconstruction, tang2023semantic}.

In practical communication, the same semantic target, such as ``water,'' is internally expressed as an isolated word, within a sentence, or through visual imagery~\cite{lee2006gesture}. These internal expressions involve different cognitive processes and likely produce different EEG patterns~\cite{ahn2023multiscale}. Prior EEG studies tie each target to a fixed internal expression by evaluating linguistic or visual imagery separately or within prescribed conditions~\cite{rel-singlemodal, lee2020neural}. Whether a semantic target remains decodable when its internal expression changes is thus still an open question.

Prior evidence of semantic transfer concerns the external stimulus rather than the internal expression, such as transfer across spoken words, written words, and pictures~\cite{simanova2014modality}.
The present study instead varies the internal expression with the semantic target fixed, similar to voice conversion that changes the speaker while preserving linguistic content~\cite{choi2023diffhiervc, choi2024dddmvc}.

In this study, we evaluate cross-imagery decoding on an imagery condition unseen during training and multi-imagery decoding that pools all imagery conditions. First, we design a multi-imagery EEG paradigm in which identical semantic targets are elicited through word, sentence, and visual imagery, and we analyze the EEG patterns across imagery conditions. Second, we propose a decoder that combines fixed filter banks with a dual dilated block (DDB) and achieves the highest multi-imagery decoding accuracy among seven baseline architectures~\cite{ang2008filter}. Third, we show that four-class accuracy exceeds chance level in all six directed cross-imagery pairs and that this result holds for almost all baseline architectures.

\begin{figure*}[t]
  \centering
  \includegraphics[width=0.9\linewidth]{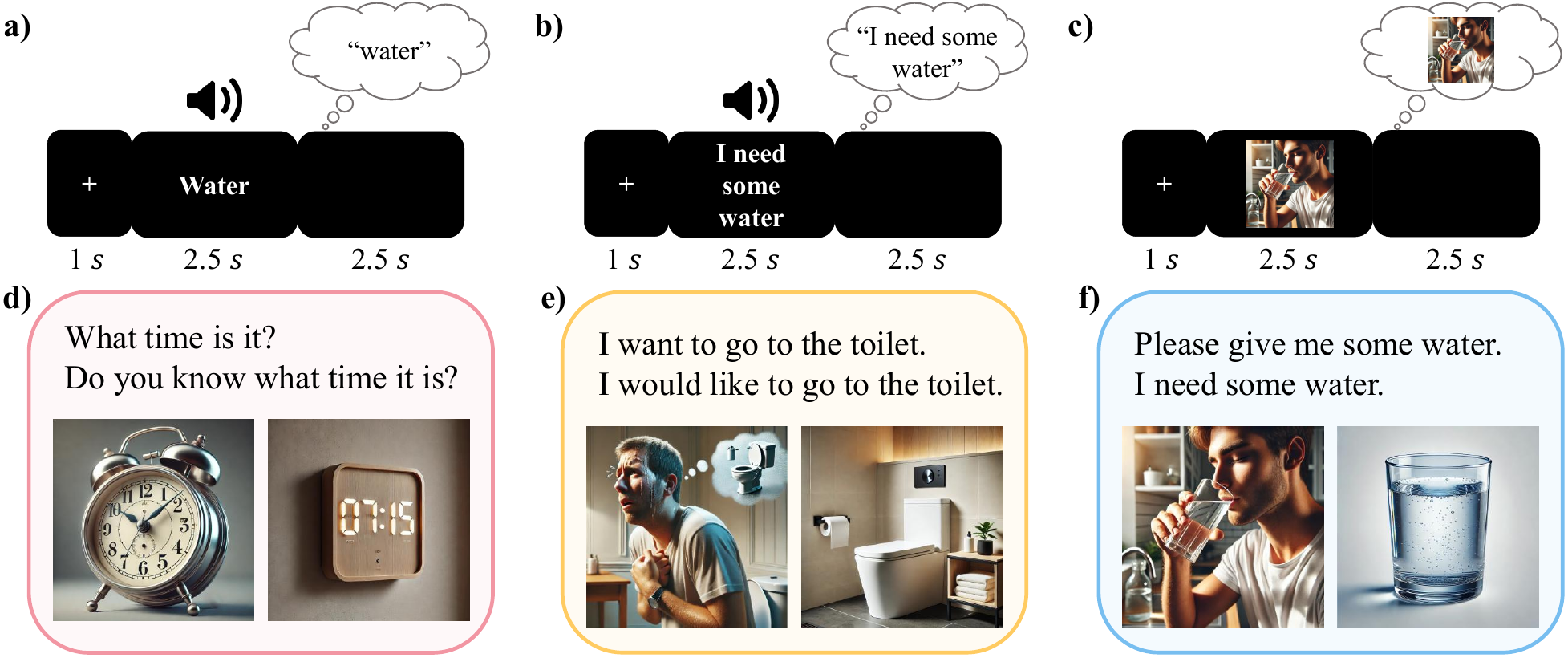}
    \caption{Experimental paradigm (a)--(c) and example stimuli (d)--(f) of the multi-imagery semantic target task. Semantic trials consist of word, sentence, and visual imagery conditions, and they are randomly interleaved with rest trials across semantic targets and imagery conditions within each session. Example stimuli are shown for the three semantic targets clock (d), toilet (e), and water (f).}
  \label{fig1}
\vspace{-12pt}
\end{figure*}

\section{METHODS}
\subsection{Experimental Paradigm}
Twenty healthy participants, 12 males and 8 females with a mean age of 26.6 $\pm$ 2.33 years, take part in the experiment, and one session per participant is analyzed. The study was approved by the Korea University Institutional Review Board (KUIRB-2025-0393-01), and all participants provided written informed consent.
As shown in Fig.~\ref{fig1}, the multi-imagery paradigm comprises three semantic targets, ``clock,'' ``toilet,'' and ``water,'' together with a rest state, which a communication BCI needs to avoid unintended output while the user is idle. Each target is expressed through word, sentence, and visual imagery conditions. Word and sentence stimuli are presented both visually and auditorily, and participants internally articulate the corresponding content without overt speech. Word imagery uses the target word itself, whereas sentence and visual imagery each use two stimuli per target. All visual stimuli are generated with OpenAI's GPT.

Each participant completes 50 trials for each combination of semantic target and imagery condition, which yields 450 imagery trials and 150 rest trials. Each trial consists of fixation, stimulus, and imagery periods lasting 1, 2.5, and 2.5~s, respectively. During the imagery period, participants remain still with their eyes open in front of a black screen and perform the instructed imagery without overt articulation. Rest trials follow the same structure, with ``Rest'' displayed during the stimulus period and no imagery performed afterward. Trials are randomly interleaved within each session across semantic targets, imagery conditions, and rest, with a short break after every 20 trials.

\subsection{EEG Recording and Preprocessing}
EEG is recorded from 64 channels placed according to the international 10-20 system at 500~Hz, with electrode impedance kept below 15~k$\Omega$. Noisy channels identified by visual inspection are reconstructed using spherical spline interpolation, and the continuous signals are bandpass filtered from 0.5 to 50~Hz.

Independent component analysis with FastICA is applied to each recording session before epoching, without semantic target or imagery condition labels. Ocular components are removed when their absolute Pearson correlation with Fp1 or Fp2 exceeds 0.8~\cite{yu2019weighted}. The corrected signals are segmented into epochs with a 0.5~s pretask interval and a 2.5~s task period for imagery or rest. Baseline correction is performed for each channel using the final 0.2~s of the pretask interval, and the task period is used for decoding~\cite{rel-baseline}.

\subsection{Data Analysis}
To characterize spectral and spatial EEG patterns across imagery conditions, log band power is computed for each trial in the conventional five bands for comparability with prior studies and in nine contiguous 4~Hz bands from 4 to 40~Hz that match the filter bank of the decoder. Emotional speech synthesis similarly analyzes how one emotion varies across expression styles and intensities~\cite{cho2024emosphere, cho2025emosphereplus}. For each channel and band, imagery versus rest effects are estimated separately for word, sentence, and visual imagery. Conditional permutation tests with correction over the channel and band search space identify locations in each participant with corrected effects in a consistent direction across all three conditions.

Variance partitioning on the same features estimates the share of variance attributable to the imagery condition, the semantic target, their interaction, and the active versus rest distinction, with a noise floor obtained from the corresponding degrees of freedom. Semantic target contrast patterns computed for each participant and imagery condition are correlated between two halves of the trials within an imagery condition and between different imagery conditions, with confidence intervals obtained by resampling across participants.

\begin{figure}[t]
    \centering
    \includegraphics[width=1.0\linewidth]{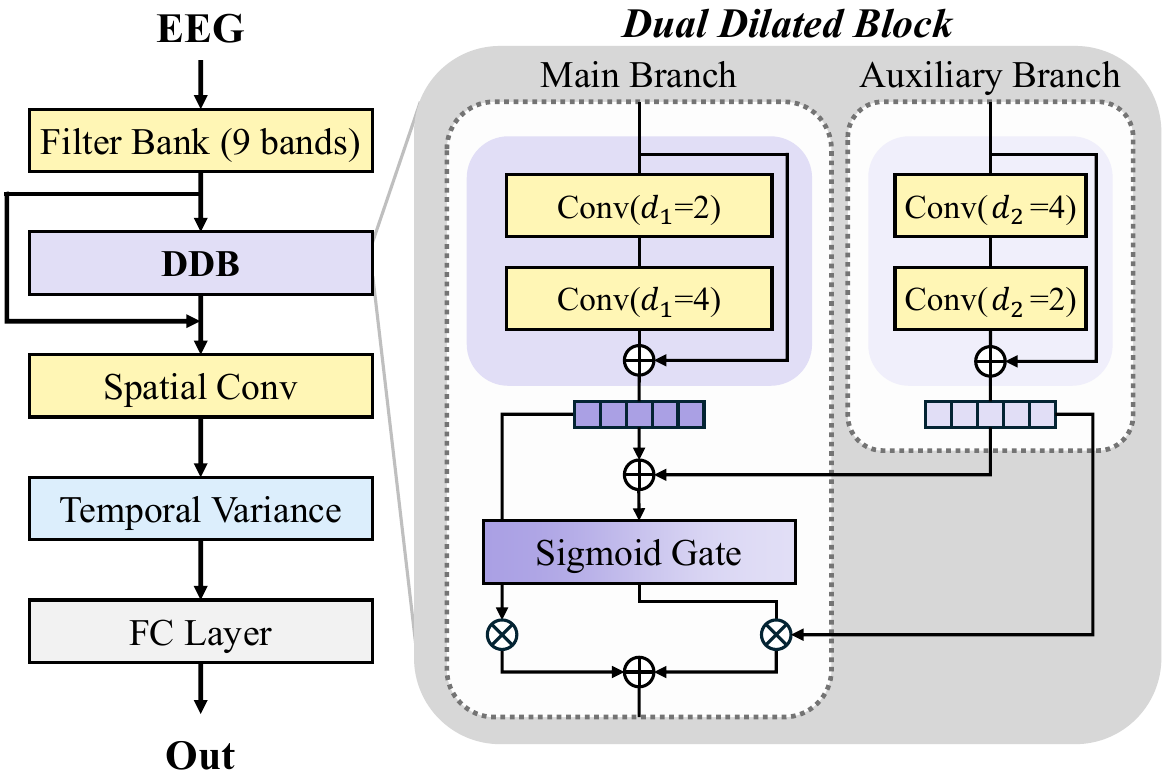}
    \caption{Overall architecture of the proposed model with the dual dilated block (DDB). The input EEG passes through a filter bank, the DDB, grouped spatial convolution, log variance pooling over temporal segments, and a linear classifier that outputs the probabilities of four classes.}

    \label{fig2}
\vspace{-12pt}
\end{figure}
\begin{table*}[!t]
\centering
\caption{Four-class decoding accuracy (\%) within and across imagery conditions.}
\label{tab:cross}

\renewcommand{\arraystretch}{1.05}
\setlength{\tabcolsep}{3pt}
\footnotesize

\begin{tabular}{l*{9}{c}}
\hline
\textbf{Model}
& \textbf{W$\rightarrow$W} & \textbf{W$\rightarrow$S} & \textbf{W$\rightarrow$V}
& \textbf{S$\rightarrow$S} & \textbf{S$\rightarrow$W} & \textbf{S$\rightarrow$V}
& \textbf{V$\rightarrow$V} & \textbf{V$\rightarrow$W} & \textbf{V$\rightarrow$S} \\
\hline
DeepConvNet~\cite{2017deepconvnet}
& 29.11$\pm$6.78 & 29.44$\pm$6.75 & 28.33$\pm$3.71
& 37.56$\pm$13.87 & 27.89$\pm$4.68 & 28.25$\pm$4.34
& 31.27$\pm$4.50 & 26.56$\pm$4.30 & 28.01$\pm$3.61 \\
ShallowNet~\cite{2017deepconvnet}
& 31.14$\pm$6.29 & 30.04$\pm$5.37 & 30.27$\pm$7.24
& 41.83$\pm$13.93 & 30.04$\pm$4.81 & 29.15$\pm$3.93
& 34.11$\pm$5.84 & 28.35$\pm$5.49 & 32.63$\pm$5.57 \\
EEGNet~\cite{2018eegnet}
& 31.05$\pm$6.54 & 31.49$\pm$7.19 & 28.98$\pm$3.81
& 40.61$\pm$14.87 & 29.10$\pm$4.46 & 28.52$\pm$3.07
& 34.00$\pm$5.40 & 27.56$\pm$4.66 & 29.89$\pm$4.20 \\
EEGConformer~\cite{2022eegconformer}
& 32.74$\pm$6.94 & 31.00$\pm$7.21 & 27.92$\pm$5.41
& 43.01$\pm$15.55 & 28.74$\pm$3.76 & 28.40$\pm$4.06
& 34.40$\pm$6.63 & 28.10$\pm$5.20 & 30.58$\pm$5.23 \\
CTNet~\cite{2024ctnet}
& 32.69$\pm$7.15 & 32.09$\pm$6.98 & 29.38$\pm$4.98
& 42.00$\pm$15.16 & 27.97$\pm$3.46 & 29.21$\pm$2.96
& 33.88$\pm$6.22 & 27.34$\pm$4.38 & 30.01$\pm$4.97 \\
LaBraM~\cite{2024labram}
& 28.68$\pm$4.45 & 27.69$\pm$4.70 & 28.44$\pm$4.28
& 33.50$\pm$6.67 & 27.99$\pm$4.32 & 28.45$\pm$4.71
& 29.21$\pm$4.47 & 27.66$\pm$3.50 & 29.14$\pm$5.00 \\
CBraMod~\cite{2025cbramod}
& 32.81$\pm$7.39 & 32.20$\pm$6.39 & 29.52$\pm$5.65
& 42.82$\pm$11.76 & 30.46$\pm$5.54 & 29.20$\pm$3.18
& 36.84$\pm$5.59 & 29.51$\pm$6.06 & 31.30$\pm$5.67 \\
\hline
\rowcolor{gray!15}
Ours
& \textbf{37.25$\pm$7.36} & \textbf{33.32$\pm$7.00} & \textbf{33.79$\pm$8.17}
& \textbf{47.07$\pm$10.59} & 32.67$\pm$5.30 & \textbf{31.97$\pm$5.98}
& 37.83$\pm$6.55 & \textbf{33.43$\pm$6.50} & \textbf{33.90$\pm$5.83} \\
Ours ($4\rightarrow2$ as $\bm{o}_1$)
& 36.95$\pm$6.07 & 32.42$\pm$6.68 & 33.08$\pm$6.77
& 46.91$\pm$10.22 & \textbf{33.83$\pm$5.78} & 31.67$\pm$5.43
& \textbf{38.53$\pm$7.30} & 33.17$\pm$6.59 & \textbf{33.90$\pm$5.97} \\
\hline
\end{tabular}\\[3pt]
    \parbox{\textwidth}{\footnotesize Mean $\pm$ standard deviation across 20 participants. $X \rightarrow Y$, training on $X$ and testing on $Y$. W, S, and V, word, sentence, and visual imagery. Bold denotes the highest value in each column.}
\vspace{-6pt}
\end{table*}

\subsection{Model Architecture}
The proposed model applies nine fixed 4~Hz filter banks spanning 4 to 40~Hz, following prior filter bank approaches that combine band representations through spatial filtering and variance features~\cite{ang2008filter, zhao2020diagnosis, kim2021fregan}. The DDB further models temporal structure with parallel branches of reversed dilation orders and learns spatial and frequency weighting jointly with the classifier~\cite{rel-multidilated, lee2022hierspeech, lee2025hierspeechpp}. As shown in Fig.~\ref{fig2}, zero-phase finite impulse response filtering yields $\bm{x}\in\mathbb{R}^{B\times F\times E\times T}$, where $B$, $F=9$, $E=64$, and $T$ denote the batch size and the numbers of bands, electrodes, and time samples.

The DDB contains a main branch with the dilation order $2\rightarrow4$ and an auxiliary branch with the reversed order $4\rightarrow2$. Each stage of a branch comprises dilated temporal convolution, normalization, ELU activation, and dropout. With $\bm{o}_1$ and $\bm{o}_2$ denoting the outputs of the main and auxiliary branches and $\bm{\Delta}=\bm{o}_2-\bm{o}_1$ denoting their difference, the DDB computes
\begin{equation}
\bm{g}=\sigma\!\left(\mathrm{Conv}_{1\times1}\!\left(\left[\bm{o}_1;\bm{\Delta}\right]\right)\right), \qquad \bm{y}=\bm{x}+\bm{o}_1+\bm{g}\odot\bm{\Delta},
\end{equation}
where $\bm{g}$ denotes the gate, $\bm{y}$ the DDB output, $[\bm{o}_1;\bm{\Delta}]$ the concatenation of $\bm{o}_1$ and $\bm{\Delta}$ along the feature channel, $\mathrm{Conv}_{1\times1}$ a pointwise convolution, $\sigma$ the sigmoid function, and $\odot$ elementwise multiplication. Temporal convolutions use a kernel size of 9 with one channel per band and dropout of 0.3.
The grouped spatial convolution uses nine groups, the log variance pooling uses four temporal segments, and the model has 27,067 trainable parameters out of 34,765 in total.

\subsection{Training and Evaluation Protocol}
All models are evaluated with 5-fold cross-validation within each participant, using identical seeded folds across conditions. Folds are assigned at the trial level and stratified by imagery condition and semantic target. Rest trials are partitioned into three equal random subsets before assignment, and temporally adjacent trials are not constrained to the same fold. Models are trained with cross-entropy loss and Adam with a learning rate of $10^{-3}$, weight decay of $10^{-4}$, and batch size of 64, without data augmentation. Checkpoints are selected by the trailing average of training loss over 10 epochs after epoch 50. Training stops after 50 epochs without improvement or at 500 epochs, and validation and test performance are not used for checkpoint selection or early stopping.

\section{RESULTS AND DISCUSSION}
\subsection{Signal Level Characteristics}
Corrected effects with a consistent direction across all three imagery conditions appear in 12 of 20 participants with the five bands and in 11 of 20 with the nine bands. However, the same channel, band, and direction occur in at most four participants. Activity related to imagery is thus largely specific to each participant rather than shared across the cohort.

Variance partitioning shows that the imagery condition and the active versus rest distinction account for the largest shares, with $\eta^2$ of 0.041 to 0.054 and 0.032 to 0.061. In contrast, the semantic target and its interaction with the imagery condition stay closer to the noise floor, with $\eta^2$ of 0.005 to 0.008 and 0.010 to 0.013.
Within this smaller semantic target component, contrast patterns are weakly reproducible within an imagery condition, with a split-half correlation of $r=0.175$ and a 95~\% confidence interval of $[0.112, 0.234]$. Contrast patterns also show a positive correspondence across different imagery conditions, with $r=0.064$ and a 95~\% confidence interval of $[0.006, 0.123]$. Semantic target information therefore appears to extend beyond a single imagery condition, although the effect is small and this analysis is exploratory.

\begin{table}[!t]
\centering
\footnotesize
\caption{Multi-imagery decoding performance (\%).}
\label{tab:multi}
\setlength{\tabcolsep}{4pt}

\begin{tabular}{llcc}
\hline
\textbf{Category} & \textbf{Model} & \textbf{Acc} & \textbf{Macro-F1} \\
\hline
\multirow{3}{*}{CNN-based}
& DeepConvNet~\cite{2017deepconvnet} & 34.87$\pm$7.50 & 34.52$\pm$7.56 \\
& ShallowNet~\cite{2017deepconvnet} & 35.14$\pm$6.44 & 34.95$\pm$6.40 \\
& EEGNet~\cite{2018eegnet} & 34.17$\pm$6.10 & 34.18$\pm$6.16 \\
\hline
\multirow{2}{*}{Transformer-based}
& EEGConformer~\cite{2022eegconformer} & 35.17$\pm$7.98 & 34.97$\pm$8.00 \\
& CTNet~\cite{2024ctnet} & 35.28$\pm$6.92 & 35.21$\pm$6.93 \\
\hline
\multirow{2}{*}{Foundation model}
& LaBraM~\cite{2024labram} & 31.34$\pm$4.02 & 31.16$\pm$4.03 \\
& CBraMod~\cite{2025cbramod} & 36.76$\pm$5.92 & 36.69$\pm$5.84$^\dagger$ \\
\hline
\rowcolor{gray!15}
Proposed & Ours & \textbf{39.14$\pm$6.75} & \textbf{38.81$\pm$6.81} \\
& Ours ($4\rightarrow2$ as $\bm{o}_1$) & 38.48$\pm$7.69 & 38.28$\pm$7.66 \\
\hline
\end{tabular}\\[3pt]
    \parbox{\columnwidth}{\footnotesize Mean $\pm$ standard deviation across 20 participants. $^{\dagger}$No significant difference from Ours after Holm correction. Bold denotes the highest value.}
\vspace{-6pt}
\end{table}

\subsection{Cross-Imagery Decoding}
For each source condition, the model is trained on its imagery trials with one of three disjoint rest subsets and evaluated on the two unseen imagery conditions with their assigned rest subsets, which yields six directed pairs. Held-out source trials serve as the within-condition reference. Participant-level accuracy is compared with chance by exact sign-flip tests with Holm correction over the six directions.

As shown in Tab.~\ref{tab:cross}, cross-imagery accuracy of the proposed model significantly exceeds chance level in all six directed pairs. The same holds for six of the seven baselines and for five directions of DeepConvNet, which indicates that the result extends beyond the proposed decoder. For the proposed model, accuracy in every cross-imagery direction nonetheless remains below the within-condition reference. Part of the decodable information is thus tied to the imagery condition, while another part carries over to an unseen condition.

\subsection{Multi-Imagery Decoding}
The proposed model is compared with each baseline using the same tests on participant-level accuracy and \mbox{Macro-F1}, with Holm correction within each metric. As shown in Tab.~\ref{tab:multi}, the proposed model improves significantly over every baseline in accuracy and over all but CBraMod in \mbox{Macro-F1}. Because the proposed model performs comparably to or above recent architectures in both settings, the findings are less likely to reflect the limitations of a single decoder.

In a branch order analysis, exchanging the dilation orders of $\bm{o}_1$ and $\bm{o}_2$ at the same parameter count yields comparable mean accuracy in both settings, as shown in Tab.~\ref{tab:cross} and~\ref{tab:multi}.

\section{CONCLUSION}
Four-class accuracy exceeds chance level in all six directed imagery pairs for the proposed decoder and most baselines, which suggests that part of the decodable information carries over to unseen imagery conditions. The absolute accuracy reflects the present evaluation setting, in which folds are assigned without a temporal adjacency constraint and a fixed stimulus set is used for each target. Future work includes a three-class design that separates the semantic targets from rest and direct decoding of the imagery condition.

\end{document}